\documentclass[11pt]{article}

\usepackage[preprint]{acl}

\usepackage{times}
\usepackage{latexsym}

\usepackage[T1]{fontenc}

\usepackage[utf8]{inputenc}

\usepackage{microtype}

\usepackage{inconsolata}

\usepackage{graphicx}

\usepackage{graphicx}
\usepackage{array,longtable,multirow}
\usepackage{makecell}
\usepackage{pifont}
\usepackage{booktabs}
\usepackage{tabularx}
\usepackage{comment}
\usepackage{multirow}
\usepackage{amssymb}

\newlength{\TaskTableWidth}
\newlength{\SurveyAvailableWidth}
\newlength{\LegalDataTableWidth}

\newcolumntype{P}[1]{%
  >{\raggedright\arraybackslash\hspace{0pt}}%
  p{#1\SurveyAvailableWidth}%
}

\newcolumntype{L}[1]{%
  >{\raggedright\arraybackslash\hspace{0pt}}%
  p{#1\LegalDataTableWidth}%
}

\newcolumntype{C}[1]{%
  >{\centering\arraybackslash}%
  p{#1\LegalDataTableWidth}%
}
\newcommand{\surveyhead}[1]{%
  {\bfseries\citeauthor{#1}\par\citeyear{#1}}%
}

\providecommand{\tablecite}[1]{}
\renewcommand{\tablecite}[1]{%
  \citeauthor{#1},\newline
  \citeyear{#1}%
}

\title{BIAS-LL: Understanding Bias in Legal Natural Language Processing}

\author{
  Xinyu Hu \\
  McGill University \\
  Montreal, Quebec, Canada \\
  \texttt{xinyu.hu3@mail.mcgill.ca}
  \And
  Steven H. H. Ding \\
  McGill University \\
  Montreal, Quebec, Canada \\
  \texttt{steven.h.ding@mcgill.ca}
  \And
  Shaocong Xie \\
  McGill University \\
  Montreal, Quebec, Canada \\
  \texttt{shaocongxie0923@gmail.com}
  \AND
  Feifan Li \\
  McGill University \\
  Montreal, Quebec, Canada \\
  \texttt{530612265lff@gmail.com}
  \And
  Jun Meng \\
  McGill University \\
  Montreal, Quebec, Canada \\
  \texttt{jun.meng@mail.mcgill.ca}
}

\begin{document}
\maketitle
\begin{abstract}
Bias in legal natural language processing (NLP) can distort factual assessments and reinforce unfair treatment in decisions affecting fundamental rights. 
Existing reviews of NLP and legal applications have not systematically examined how research objectives, reference standards, and legal settings jointly shape the interpretation of bias findings. 
We present a scoping review of 32 studies between 2017 and 2026, and introduce BIAS-LL, a five-dimensional framework that connects bias characterization, implementation methods, assessment, stated implications, and legal language data through research on bias in NLP technologies and legal ecosystem. 
Our review identifies reliance on historical reference labels, heterogeneous bias measures, and mitigation outcomes that vary across attributes and criteria, highlighting why task performance alone cannot establish bias reduction or fairer legal treatment. 
These findings motivate a research agenda focused on legally grounded bias definitions, comparable evaluation, and human–AI workflows to better understand how model outputs influence legal decisions and affected communities. 


\end{abstract}

\section{Introduction}

As NLP continues to advance, its value in the legal field has become increasingly apparent. 
NLP methods have improved performance across a wide range of legal tasks, such as statute retrieval~\cite{louis2023finding}, document analysis, and judgment prediction~\cite{chalkidis2022lexglue}.
However, their successful application in legal practice requires more than high task accuracy. 
It also requires attention to the legal context, procedural fairness, and the consequences of model outputs for affected individuals~\cite{medvedeva2023legal}.  
Therefore, bias is a central concern because biased results may reinforce unfair treatment within legal processes~\cite{xue2024leec}. 

Concerns about bias in legal applications long predate the development of legal NLP. 
For example, \citet{sellin1935race} examined racial and nationality-based disparities in sentencing and their relationship to judicial prejudice. 
In NLP, studies of word embeddings have likewise shown that representations learned from text can encode gender and racial biases~\citep{jinturkar2023racial}. 
These concerns converge in legal NLP, where models may learn biases reflected in legal materials and reproduce them in their predictions or generated responses ~\cite{sevim2023gender}. 
Recent research has investigated many forms of bias in legal texts, such as gender, race, age, ethnicity, and defendant state~\cite{xue2024leec}. 
Such biases may contribute to discriminatory outcomes and broader social harms, and disparities in predictive performance and reliability can weaken the trustworthiness of legal NLP~\cite{korkanti2024detecting}. 
These findings highlight the need to examine bias in both legal language and model behavior to reduce the risk of unfair treatment in NLP-assisted legal applications.


\begin{figure*}[t]
    \centering
    \includegraphics[
        width=\textwidth,
        height=0.6\textheight,
        keepaspectratio
    ]{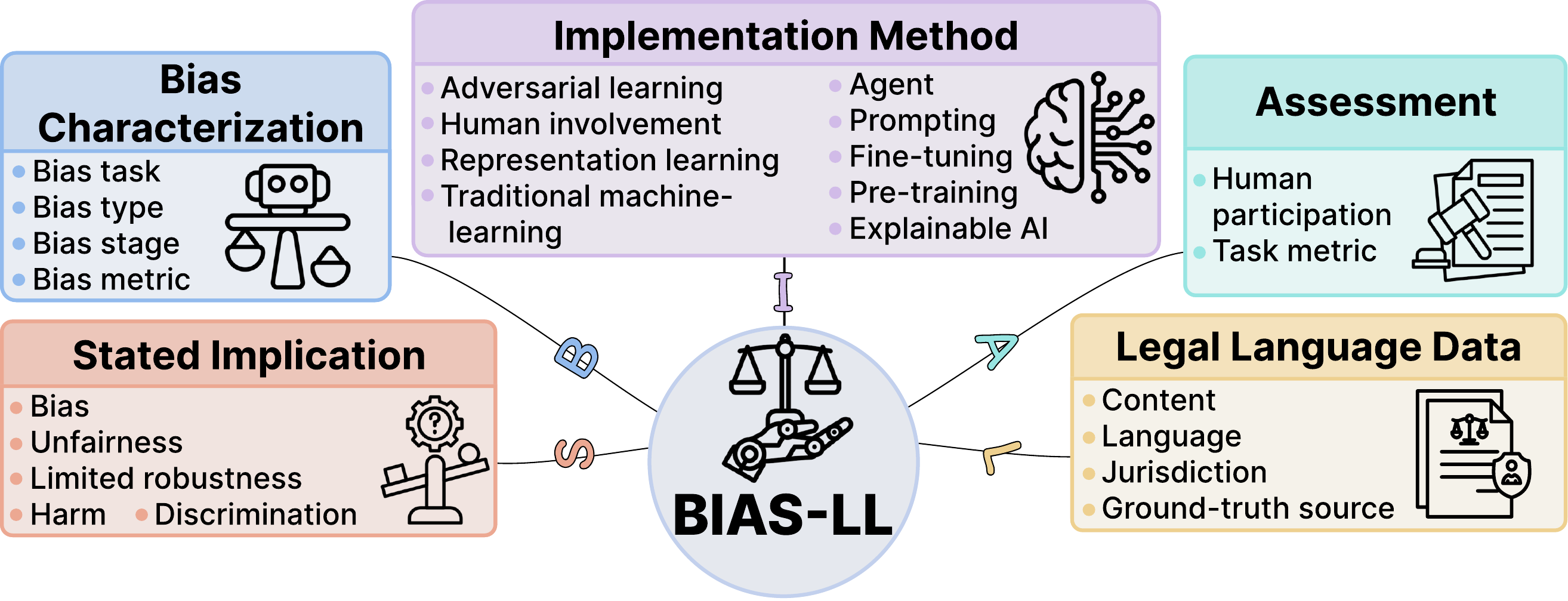}
    \caption{Overview of the BIAS-LL framework for systematizing bias in legal NLP studies across five dimensions.}
    \label{fig:bias_framework}
\end{figure*}

Existing reviews provide complementary foundations for studying bias in legal NLP. 
General NLP reviews examine normative assumptions and the relationship between bias measures and harms~\cite{li2022fairness}.
LLM surveys organize bias evaluation and mitigation techniques~\cite{gallegos2024bias}. 
Legal NLP surveys synthesize tasks, datasets, models, and deployment challenges, including bias~\cite{ariai2025natural}. 
Building on these foundations, a focused synthesis is needed to connect how bias is conceptualized, investigated, and interpreted within legal settings. 
This requires bringing together research on bias in NLP technologies and research using NLP to examine legal materials and institutions. 
In these studies, reference labels, evaluation criteria, and legal contexts shape what findings can establish about bias. 
Examining these relationships is essential for distinguishing task performance from bias reduction and interpreting claims about consequences for legal practice.


To address this gap, we present a scoping review of 32 studies from 1 January 2017 to 1 October 2026, integrating these two strands of legal NLP bias research.
Our contributions are threefold:  
(1) We introduce \textbf{BIAS-LL}, a review framework that jointly organizes bias characterization, implementation methods, assessment, stated implications, and legal language data. 
(2) We synthesize relationships across these dimensions to clarify how research objectives, reference sources, evaluation choices, and legal settings constrain interpretation and transferability of bias findings. 
This analysis distinguishes evidence of model behavior from claims about bias reduction and anticipated consequences for practitioners and affected communities. 
(3) We derive a research agenda that links identified gaps to concrete directions for legally grounded bias definitions, comparable evaluation, and studies of human--AI legal workflows. 
A central finding is that 24 of the 32 reviewed studies rely on historical judicial decisions as ground-truth labels for model development or evaluation. 
However, these decisions may reflect existing inequalities, so improved predictive agreement with them does not necessarily demonstrate reduced bias or fairer treatment in legal practice. 
These contributions guide three research questions:

\begin{description}
    \item[RQ1:] How is bias conceptualized, and what forms does it take?
 
    \item[RQ2:] How is bias managed in different tasks, jurisdictions, languages, and evaluation? 

    \item[RQ3:] What do the findings imply for legal practice and affected communities?

    
\end{description}


\section{Scope and Selection Methodology}
This section describes the evidence corpus’s scope and the methodology used to construct it. 
To provide broad and up-to-date coverage, we included both peer-reviewed publications and preprints between January 1, 2017, and October 1, 2026. 
To identify relevant studies, we conducted keyword-based searches across academic literature search platforms, including ACM Digital Library, DBLP, Google Scholar, IEEE Xplore, and Scopus. 
We constructed search queries by combining either "legal" or "juridical" with one of four terms: "bias", "fair", "discrimination", or "harm".
The latter three terms targeted relevant studies whose titles did not explicitly mention "bias". 
We supplemented these searches with targeted keyword searches of publications from eight major conferences within the same publication period: AAAI, ACL, COLING, EMNLP, ICML, IJCAI, NAACL, and NeurIPS.

Study selection was conducted manually in two stages. 
First, two reviewers screened the titles and abstracts of 123 candidate records, excluding those clearly unrelated to the legal domain or to bias. 
Studies focused on non-legal applications, such as advertising~\cite{heidary2024discrimination}, were excluded even when they addressed bias and had potential legal implications. 
Second, the full texts of the remaining publications were examined to determine whether NLP-based methods were used. 
Studies that examined legal issues without using such methods were excluded. 
A third reviewer checked the screening decisions, and all three reviewers jointly assessed eligibility and made the final inclusion and exclusion decisions. 
This process resulted in 32 studies being included in the review.

\section{BIAS-LL Review Framework}

As shown in Figure~\ref{fig:bias_framework}, BIAS-LL organizes the collected studies along five dimensions:
\textbf{B}ias characterization,
\textbf{I}mplementation method,
\textbf{A}ssessment,
\textbf{S}tated implication, and
\textbf{L}egal \textbf{L}anguage data. 
These five dimensions structure Tables~\ref{tab:bias-l-distribution}--~\ref{tab:legal-data-methodology} and guide the review across the research questions. 

\subsection{B: Bias Characterization}
\label{sec:framework-bias}
This dimension describes how a study formulates and operationalizes its investigation of bias. 
It includes four categories: task, type, stage, and metric.

\textbf{Bias Task} represents the goals of research on bias in legal NLP. 
\textit{Identification} explores or diagnoses previously unknown or underspecified forms, sources, targets, or mechanisms of bias in the legal ecosystem. 
\textit{Detection} provides an evidence-based test of whether a predefined bias exists in legal system. 
\textit{Measurement} quantifies its magnitude or distribution, 
whereas \textit{Evaluation} systematically assesses fariness or bias of legal artifacts across predefined criteria. 
\textit{Mitigation} implements and empirically validates an action to reduce predefined bias in legal materials and mechanism. 
These tasks may occur within the same study, and are distinct from legal application tasks such as judgment prediction.

\textbf{Bias Type} describes the bias category in legal NLP.
It includes demographic and social attributes, such as race~\cite{alsadi2025designing}, case-related and institutional factors (e.g., defendant state and court identity~\cite{santosh2024towards}), and cognitive, procedural, or linguistic mechanisms (e.g., anchoring~\cite{santtila2026cognitive}, evidence order~\cite{bessis2026legal}, and semantic framing~\cite{hwang2026framing}). 
Interpreting difference requires considering the task and comparison’s normative assumptions~\citep{blodgett2020language}.

\textbf{Stage} represents the position of bias examined in legal NLP workflow. 
\textit{Data} stage concerns the content and composition of legal materials and annotations. 
\textit{Representation} stage concerns associations encoded in embeddings or other learned representations. 
\textit{Model} stage concerns predictions, generated responses, and dependencies on input features. 
\textit{Evaluation} stage concerns the criteria and procedures for assessing performance or bias. 
\textit{Institution} stage concerns bias in the practices and decision-making of judicial institutions. 
These stages organize bias research across legal materials, NLP technologies, and judicial practices, with studies potentially addressing multiple stages.

\begin{figure}[h]
    \centering
    \includegraphics[width=\linewidth]{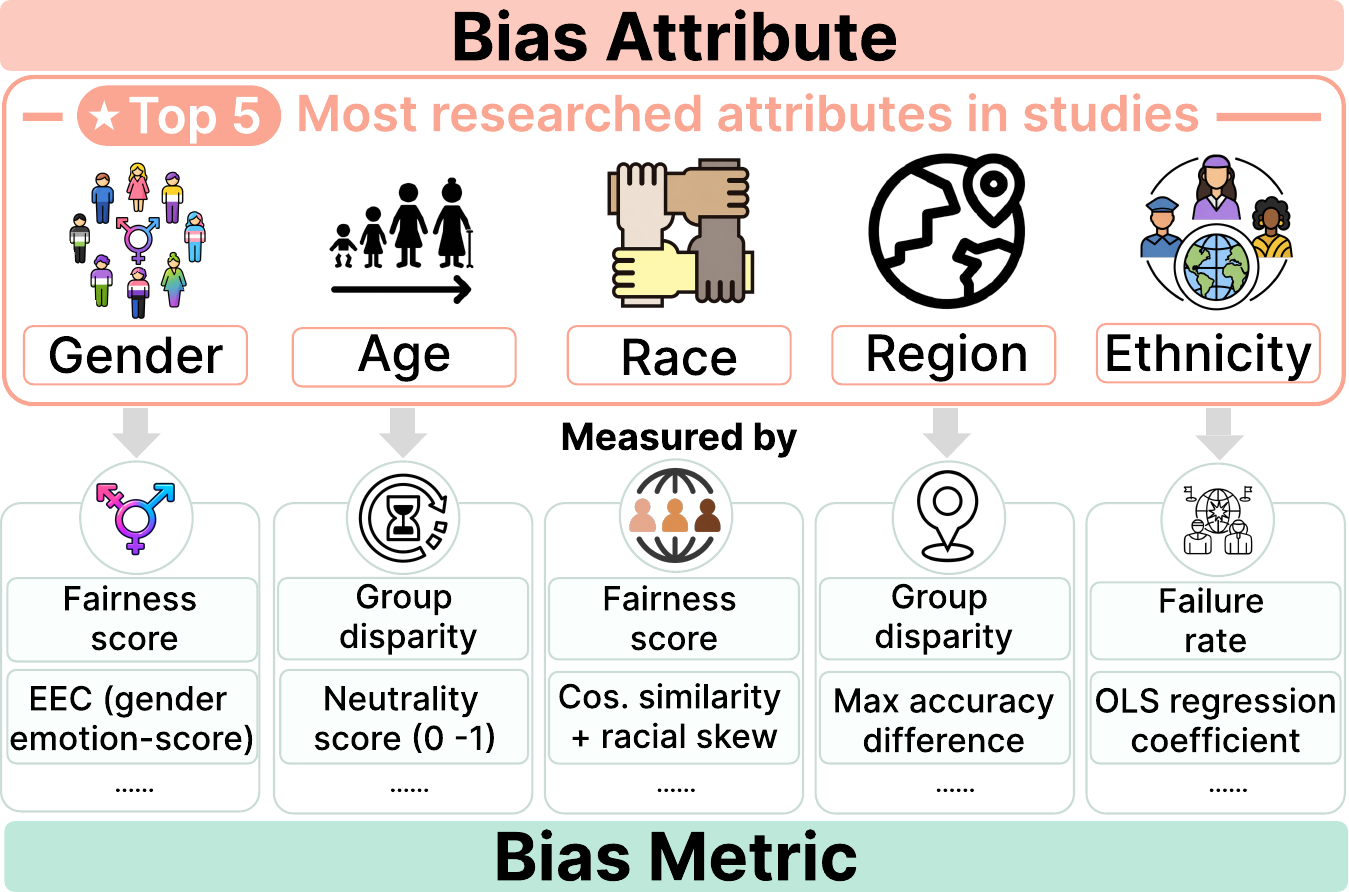}
    \caption{Top five bias attributes and their commonly used metrics in reviewed studies. Cos. = cosine.}
    \label{fig:attribute_metric}
\end{figure}

\textbf{Bias Metric} quantifies bias-related pattern in legal NLP, including associations, group disparities, responses to controlled input changes, and reliability differences. 
Interpretation depends on the bias task, type, and stage. 
Based on Table~\ref{tab:bias-evaluation}, Figure~\ref{fig:attribute_metric} shows the five most frequently studied bias attributes and examples of associated bias metrics.

\subsection{I: Implementation Method}
\label{sec:framework-methods}
This dimension describes the legal NLP models and approaches used.
The following categories capture complementary methodological choices and may be combined within one study. 
\textbf{Model} lists all the computational models used in legal NLP bias research, including all main and comparison models. 
Examples include 
Qwen~\cite{hwang2026framing} as LLMs, LegalBERT~\cite{deshmukh2025data} as transformer, and Word2Vec~\cite{gumusel2022annotation} as embedding models. 
Conventional models include logistic regression, support vector machines, and random forests~\cite{alsadi2025designing}. 


\textbf{Approach} specifies the NLP techniques and methodological strategies used to research bias in legal applications. 
Different approaches can contribute to one study. 
\textit{Adversarial learning} uses competing training objectives to reduce unwanted attribute dependencies in legal NLP models while preserving task-relevant information~\cite{korkanti2024detecting}. 
\textit{Agent} coordinates model actions within legal workflows that may involve information retrieval, tool use, or iterative revision~\cite{de2024advancing}. 
\textit{Explainable AI} provides interpretable explanations of model predictions, helping researchers examine potentially biased reliance on features of legal texts or cases~\cite{alsadi2025designing}. 
\textit{Fine-tuning} adapts an existing model through additional parameter updates for a particular task, domain, or bias-related objective~\cite{santosh2024towards}. 
\textit{Human involvement} incorporates human knowledge or judgment into the research approach, such as annotation, the formulation of legal criteria, or intervention design~\cite{senubekti2026expert}. 
\textit{Prompting} guides model behavior through instructions, examples, and contextual information, supporting legal studies~\cite{xue2025justeva}. 
\textit{Pre-training} learns broadly reusable representations from general or legal-domain data, including through continued training on legal materials~\cite{li2022fairness}. 
\textit{Representation learning} learns or modifies representations of legal language, documents, or cases~\cite{jinturkar2023racial}. 
\textit{Traditional machine learning} applies conventional predictive algorithms to text-derived features, potentially combined with structured case information~\cite{javed2024artificial}.

\subsection{A: Assessment}
\label{sec:framework-assessment}

This dimension describes how a study assesses the quality of its main task. 
It comprises human participation in assessment and task performance metrics. 
\textbf{Human participation} involves judging output quality, checking legal relevance, verifying annotations, or providing reference assessments~\cite{hwang2026framing}. 
Its meaning depends on the participants' assigned role and the criteria they apply. 
A binary \textit{yes} or \textit{no} label indicates whether each study reports such participation. 

\textbf{Task metric} describe the performance evaluation against a task-specific reference, such as accuracy, F1, and agreement measures~\cite{alsadi2025designing}. 
Their role differs from that of bias measures, although the same metric may serve both purposes. 
For example, overall F1 summarizes predictive performance, whereas differences in F1 across groups may operationalize a disparity~\cite{deshmukh2025data}. 
Similarly, annotation agreement indicates consistency among annotators, but does not by itself establish the validity of their judgments~\cite{doumanas2026unbiasing}. %
Therefore, BIAS-LL distinguishes metrics by the research question they address, not by their names alone. 

\begin{figure*}[t]
    \centering
    \includegraphics[width=\textwidth]{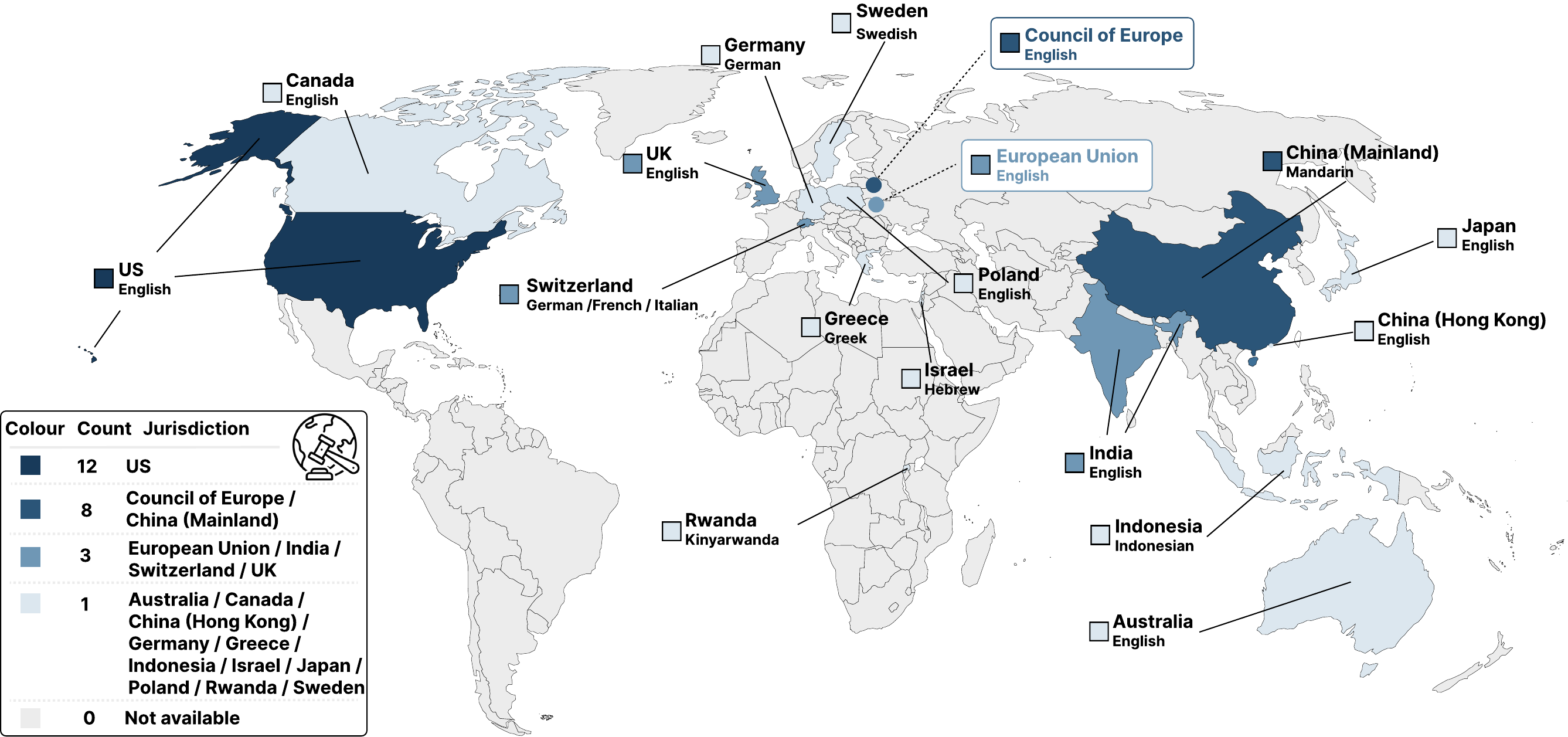}
    \caption{Distribution of included studies by jurisdiction. The bottom-left legend shows study counts, with darker-coloured squares indicating more studies. Jurisdictions listed alphabetically within each count category. Map labels indicate jurisdiction names, with the corresponding dataset languages displayed below. }
    \label{fig:world_map}
\end{figure*}

\subsection{S: Stated Implications}
\label{sec:framework-implications}
This dimension records authors' interpretations of their findings, focusing on five categories. 
These claims are interpreted in relation to each study's evidence and legal context, without implying a fixed progression from bias to harm. 

\textbf{Bias} covers authors' claims that examined artifacts exhibit bias, supported by evidence, e.g., word embeddings revealing racial bias in judicial opinions by associating African-American names with negative concepts~\cite{rice2019racial}. 
It captures bias as a reported finding, distinct from bias as a research object. 
Unfairness and discrimination cover authors' claims of unjustified treatment or disadvantage in legal contexts. 
\textbf{Unfairness} concerns differences in treatment, opportunities, or the distribution of benefits and burdens~\cite{freiberger2024legally}, whereas \textbf{discrimination} specifically concerns disadvantage associated with attributes, such as education and employment status~\cite{xue2024leec}. 
\textbf{Limited robustness} covers claims of model unreliability under changes in legal inputs, conditions, or data distributions. 
Examples include sensitivity to legally irrelevant perturbations~\cite{zhang2024ljpcheck} or equivalent reformulations~\cite{hwang2026framing}. 
These failures may reflect bias when they produce systematic, unjustified differences in assessments. 
\textbf{Harm} covers claimed adverse consequences for people, legal institutions, or society, including inaccurate legal assessments, unequal access to assistance, correction burdens, and compromised procedural interests~\cite{santtila2026cognitive}. 
We distinguish examined consequences from anticipated risks. 
Changes in technical metrics alone do not establish changes in real-world harm~\cite{matthews2022gender}. 

\subsection{-LL: Legal Language Data}
\label{sec:framework-data}

This dimension describes natural language data from the legal domain and the associated annotations used in the reviewed studies. 
It includes content, jurisdiction, language, and ground-truth source. 
\textbf{Content} provides the natural language materials and datasets used to research bias in legal NLP.
These include judicial decisions, case summaries~\cite{deroy2023questioning}, privacy policies~\cite{freiberger2024legally}, legal case vignettes, and prompt--response pairs~\cite{santtila2026cognitive}. 
The resources includes original documents, curated corpora and benchmarks~\cite{gumusel2022annotation}, and evaluation inputs constructed or transformed through procedures such as controlled perturbation~\cite{linze2026changes}.

\textbf{Jurisdiction} identifies the legal system or institutional setting to which the legal language data or evaluated scenarios relate, such as Council of Europe, and US~\cite{bozdag2024measuring}. 
It can concern a national legal system, a particular court, or a supranational legal institution. 
This field refers to the context represented by the materials, not the location of the authors. 
A dataset may cover multiple jurisdictions, whose legal assumptions and decision structures require separate consideration. 
Figure~\ref{fig:world_map} demonstrates the distribution of included studies by jurisdiction on a world map.

\textbf{Language} identifies the linguistic medium through which legal content is expressed in the analyzed datasets. 
Examples include natural languages such as English, German~\cite{santosh2025fairness}, and Greek~\cite{doumanas2026unbiasing}. 
Where translation is involved, the original language and the language presented to the model play distinct roles. 
As shown in Figure~\ref{fig:world_map}, language coverage is interpreted alongside jurisdiction, since the two attributes do not have a one-to-one relationship, such as Switzerland~\cite{santosh2024towards}.

\textbf{Ground-Truth Source} describes how the labels or reference answers used for studies are obtained and what they represent. 
\textit{HIST} denotes labels taken from historical judicial decisions, such as recorded verdicts or sentences~\cite{bessis2026legal}. 
\textit{DOCT} denotes reference labels derived from legal rules, legal standards, or standard answers explicitly designated for the task~\cite{sevim2023gender}. 
\textit{EXPERT} denotes labels assigned by annotators with relevant legal or domain expertise~\cite{doumanas2026unbiasing}. 
\textit{SYN} denotes artificially generated labels, including those produced through controlled rules, simulation, or generative procedures~\cite{tripathi2024insaaf}. 
This label concerns the construction of reference labels, not only the use of synthetic inputs alone. 
\textit{PROXY} denotes labels used as substitutes for the target concept without directly measuring it, such as using VADER scores as neutrality proxies ~\cite{xiao2026measuring}. 
These labels may co-occur when a study uses multiple reference sources or adopts a source-derived label as a proxy~\cite{chen2022knowledge}.

\begin{table*}[htbp!]
\centering
\renewcommand{\arraystretch}{1.2}
\setlength{\tabcolsep}{4pt}
\resizebox{\textwidth}{!}{%
\begin{tabular}{|l|l|l|}
\hline
\multicolumn{1}{|c|}{\textsf{\textbf{Dimension}}} &
\multicolumn{1}{c|}{\textsf{\textbf{Category}}} &
\multicolumn{1}{c|}{\textsf{\textbf{Distribution (n)}}} \\
\hline
\multirow[c]{4}{*}{\textsf{\textbf{B: Bias characterization}}} &
\textsf{Task} &
\textsf{Evaluation (20); Mitigation (12); Measurement (10); Detection (9); Identification (6)} \\
\cline{2-3}
&
\textsf{Type} &
\textsf{Gender (18); Age (10); Race (8); Region (5); Ethnicity (4) ......} \\
\cline{2-3}
&
\textsf{Stage} &
\textsf{Model (21); Data (11); Representation (7); Evaluation (5); Institution (5)} \\
\hline
\multirow[c]{4}{*}{\textsf{\textbf{I: Implementation method}}} &
\textsf{Model} &
\textsf{BERT-based (11); GPT-based (9); LLaMA-based (6); SVM (5); Random forest (4)......} \\
\cline{2-3}
&
\multirow[c]{2}{*}{\textsf{Approach}} &
\textsf{Representation learning (17); Human Involvement (13); Prompting (13); Fine-tuning (12);} \\
& &
\textsf{Traditional machine learning (10)......} \\
\hline
\textsf{\textbf{A: Assessment}} &
\textsf{Human participation} &
\textsf{Yes (7); No (25)} \\
\hline
\textsf{\textbf{S: Stated implications}} &
\textsf{Reported claims} &
\textsf{Bias (32); Unfairness (26); Discrimination (15); Limited robustness (11); Harm (7)} \\
\hline
\multirow[c]{3}{*}{\textsf{\textbf{L: Legal language data}}} &
\textsf{Jurisdiction} &
\textsf{US (12); Council of Europe (8); China (Mainland) (8); India (3); Switzerland (3)......} \\
\cline{2-3}
&
\textsf{Language} &
\textsf{English (23); Chinese (8); German (4); French (3); Italian (3)......} \\
\cline{2-3}
&
\textsf{Ground-truth source} &
\textsf{HIST (24); EXPERT (10); SYN (9); PROXY (8); DOCT (3)} \\
\hline
\end{tabular}%
}
\caption{Summary of 32 reviewed studies across the BIAS-LL
framework. Counts indicate the number of studies in each category. Categories are arranged from left to right in descending order of study count. Categories may overlap. (n) denotes the number of studies. Where ellipses, "......", appear, only the five categories with the highest counts are shown. The ellipses indicate additional categories beyond those displayed in the table. }
\label{tab:bias-l-distribution}
\end{table*}

\section{Findings and Analysis}
\label{sec:findings}
Table~\ref{tab:bias-l-distribution} summarizes 32 reviewed studies. 
Drawing on this overview and the evidence in Tables~\ref{tab:bias-evaluation} --~\ref{tab:approach-statistics}, we address the research questions below.

\subsection{RQ1: Legal NLP Bias Conceptualization} 

Bias in legal NLP shares manifestations with broader NLP bias, including stereotypical associations and disparities in predictive performance~\cite{matthews2022gender}. 
However, its legal significance depends on the rules, procedural requirements, and institutional background that govern the application. 
Differences in model behavior may reflect legally relevant distinctions or unjustified sensitivity to irrelevant information~\cite{zhang2024ljpcheck}. 
Therefore, interpreting these differences requires examining their legal justification and how the model output influences the assessment of facts, the treatment of parties, and decisions. 
The distinction lies in connecting computational evidence to the standards and consequences of legal practice~\cite{wachter2021fairness}.

Table~\ref{tab:bias-l-distribution} demonstrates gender as the most frequently studied bias type, appearing in 18 studies. 
This prominence is consistent with the longstanding attention to gender bias in broader NLP research~\cite{dinan-etal-2020-multi}. 
Legal NLP also examines specific type tied to legal roles and institutions, such as defendant-state bias~\cite{vijay2024can}. 
The relevance and manifestations of such biases may change with social relations, legal norms, and institutional arrangements~\cite{tankard2017effect}. 
These changes may reduce or remove existing sources of bias, while introducing new forms or making previously overlooked ones recognizable~\cite{dovidio2000aversive}. 
Hence, the categories identified in this review should remain open to revision as legal and social contexts develop in the future.

In legal systems, bias can be embedded in legal rules~\cite{sevim2023gender}, practitioners' judgments, and institutional practices~\cite{xue2024leec}. 
NLP introduces computational stages at which bias can manifest, including learned representations~\cite{jinturkar2023racial} and model outputs~\cite{deroy2023questioning}. 
Legal and institutional biases may appear in the legal language data used to develop these technologies. 
For example, ~\citep{tripathi2024insaaf} observe that LLMs may reproduce social biases learned from training data, potentially reinforcing stereotypes, discrimination, and prejudice in legal applications. 
At the evaluation stage, practitioners' assumptions sometimes influence reference answers, judgments of legal relevance, and assessments of model outputs~\cite{santosh2024towards}. 
Although the model stage receives the most attention in the corpus, appearing in 21 studies, understanding bias in legal NLP also requires understanding its connections with legal language data, representations, evaluation practices, and institutions.

\subsection{RQ2: Bias Management} 
Managing bias in legal NLP requires defining the phenomenon, affected parties, and criteria for identifying unjustified differences~\cite{wachter2021fairness}. 
For established biases, prior definitions, comparison designs, and mitigation strategies can be selectively adapted when relevant legal circumstances are comparable. 
Like reasoning from legal precedent, this process requires examining whether the relevant circumstances are sufficiently comparable~\cite{schauer2017analogy}. 
Emerging biases and cross-jurisdictional applications also require attention to applicable legal principles and contemporary social and cultural contexts~\cite{teubner1998legal, goldbach2019legal}. 
Building on these considerations, we examine bias tasks, jurisdictional and linguistic background, methodological approaches, and evaluation practices, followed by an analysis of their interrelationships across the reviewed studies.

Specifying the bias task is a key step in defining the objective of bias management.
In BIAS-LL, these tasks examine or address systematic disparities, stereotypes, and sensitivity to legally irrelevant information~\cite{li2022fairness, matthews2022gender}, whereas legal tasks serve practical needs such as judgment prediction~\cite{chalkidis2019neural}. 
Legal background help establish which biases matter and how they should be investigated, particularly when biased interpretation or weighting of relevant facts may hinder justice. 
Therefore, bias research complements legal task development by revealing unreliable or unjustified model behavior and supporting fairness, accountability, and access to justice.

Bias management requires separate consideration of language and jurisdiction.
English appears in 23 of the 32 studies across several jurisdictions as shown in Figure~\ref{fig:world_map}. 
However, shared languages can differ in usage, such as American and British English~\cite{gonccalves2018mapping}. 
Countries can include multiple languages or legal systems, such as English and French in Canada~\cite{lepage2013evolution}, Mainland and Hong Kong in China~\cite{chen2000interpretation}. 
Supranational legal orders further complicate the correspondence between countries and jurisdictions~\cite{grabowska2022systemic}. 
Transferring bias definitions, evaluation criteria, or mitigation strategies therefore requires examining linguistic differences, translation effects, and applicable legal standards. 
Approach selection should follow the objectives. 
BERT-based models remain the most common family, while representation learning, human involvement, and prompting are the leading approaches in Table~\ref{tab:bias-l-distribution}. 
These approaches support different investigations and interventions.
Scenario testing examines sensitivity to evidence order and presentation~\cite{bessis2026legal}. 
Mitigation can target representations, training, or prompts~\cite{chalkidis2022fairlex}. 
Their value depends on whether they reveal or reduce the targeted bias under legally justified evaluation criteria and address real-world legal needs.

Human judgment remains important through annotation and assessment, with expert-derived references in 10 studies and direct human assessment in 7. 
Historical judicial decisions are the most common reference with 24 studies. 
Although previous judgments can inform legal reasoning, using them as prediction targets can preserve historical inequities in model development and evaluation~\cite{gumusel2022annotation}. 
Therefore, agreement with these references does not independently establish reduced bias. 
Evaluating bias management requires distinguishing task performance from changes in the targeted bias. 
Task metrics assess performance against reference targets, but bias metrics examine targeted associations, disparities, or sensitivities. 
Their roles sometimes overlap, such as group-wise macro-F1~\cite{chalkidis2022fairlex}, and sensitivity to legally irrelevant perturbations~\cite{zhang2024ljpcheck}. 
Reporting legally relevant bias measures alongside task performance helps determine whether improvements in one criterion conceal persistent or increased disparities in another. 

Examining these dimensions together reveals connections between bias objectives, methodological choices, and evaluation criteria. 
Representation learning supports the analysis and mitigation of attribute-related biases, such as gender and race~\cite{matthews2022gender}. 
Prompting further broadens the experimental scope to procedural biases, including sensitivity to evidence order and intermediate judgments~\cite{linze2026changes}. 
These research objectives require corresponding criteria for assessing whether bias has been effectively managed. 
Task evaluation commonly uses accuracy, precision, recall, and F1, whereas bias metrics vary with the phenomena and research objectives examined. 
This variation complicates the establishment of shared evaluation standards and limits comparisons of bias management across studies. 
Legal and linguistic background further complicates the scope of these assessments. 
Findings from English translations of Polish cases do not establish equivalent behavior in Polish-language legal workflows~\cite{bessis2026legal}. 
Hence, claims of successful bias management require specifying which bias is addressed, under which evaluative standard, and within which legal and linguistic setting.

\subsection{RQ3: Practical and Societal Implications} 
Limited robustness highlights practical vulnerabilities, unfairness and discrimination emphasize societal concerns, and bias and harm cover both. 
Robustness concerns the dependability of legal NLP under changing conditions. 
Functional tests reveal failures hidden by aggregate performance~\cite{ribeiro2020beyond}, and adversarial evaluations expose susceptibility to manipulative framing and prompt injection~\cite{yi2025benchmarking}. 
These findings indicate that outputs can change despite unchanged legally relevant information, potentially compromising legal assistance. 
However, vulnerability to manipulation does not itself establish demographic bias or legal harm. 
Claims of unfairness and discrimination concern how the benefits and burdens of legal NLP are distributed. 
When outputs inform legal judgments, unequal performance can translate into differences in how claims are understood, evaluated, or challenged~\cite{chen2026can}. 
These effects can concern individuals who never directly interact with the technology. 

Bias and harm connect computational behavior with its implications for society.
Adversarial manipulation offers one possible pathway to biased or harmful outputs, while ordinary use can reproduce patterns inherited from legal materials~\cite{sevim2023gender}. 
If these outputs shape factual assessments or professional judgments, technical problems can acquire consequences for legal rights and outcomes. 
Some problems remain obscured by evaluation choices. 
For example, ~\citep{zhang2024ljpcheck} found that the model mishandled voluntary surrender, increasing the predicted sentence from 12 to 20 months and potentially affecting defendants’ rights if used in sentencing. 
Other consequences may arise downstream through human reliance, institutional routines, or difficulties in contesting errors. 
Therefore, the reviewed implications identify vulnerabilities and possible consequences, without establishing the full extent of bias or harm in legal workflows~\cite{santtila2026cognitive}. 

\section{Future Research Agenda}
\label{sec:agenda}

The three research questions identify complementary gaps in conceptualizing bias, evaluating its management, and establishing its practical consequences.
Based on it, we outline the corresponding directions for future legal NLP research.


\textbf{Gap 1.} RQ1 shows that similar computational patterns can have different legal meanings, so interpreting an association or disparity requires explicit grounds for distinguishing legally relevant differences from potentially unjustified treatment.
Examining bias at individual stages also leaves questions about how patterns in legal materials relate to representations and model outputs. 

\textit{Future agenda.} Studies should specify the affected parties, comparison conditions, and legal principles underlying each bias claim. 
Case-based datasets could annotate factual content, evidential status, legal relevance, and potentially prejudicial framing.
Linking source passages, representations, and outputs for the same cases would help examine where patterns persist or change. 
Definitions and annotations should record the applicable legal context and date, allowing reassessment as legal and social norms evolve~\cite{udechukwu2026culturally}. 


\textbf{Gap 2.} RQ2 identifies heterogeneous evaluation criteria and reference sources alongside uneven linguistic and jurisdictional coverage. 
This limits comparisons between management approaches and evidence supporting transfer across legal settings. 
Agreement with historical prediction targets also provides insufficient evidence of bias reduction. 

\textit{Future agenda.} In a jurisdiction, researchers could compare original documents with legally validated translations of the same cases, holding the model, task, and relevant facts constant. 
Cross-jurisdictional comparisons should document differences in applicable rules and expected outcomes. 
For cross-border applications, datasets could link proceedings concerning the same dispute. 
Approaches addressing comparable objectives should be evaluated using shared test sets and baselines, with explicit group definitions and reference standards. 
Reporting task performance alongside targeted bias measures, reliability disparities, and uncertainty would reveal improvements and trade-offs~\cite{santosh2025fairness}. 
This common protocol should preserve criteria appropriate to each legal context rather than impose a single universal bias score.


\textbf{Gap 3.} RQ3 identifies practical vulnerabilities and potential societal consequences, but technical findings alone do not establish how NLP changes professional decisions or affects communities. 
The gap concerns how model outputs influence legal outcomes and burdens through human reliance. 

\textit{Future agenda.}
Researchers should work with practitioners and affected communities to identify specific needs, such as statute retrieval or evidence summarization~\cite{doumanas2026unbiasing}.
Controlled comparisons of assisted and unassisted workflows could track when users accept, revise, or reject outputs and how these actions affect subsequent judgments.
Evaluation should measure factual omissions, correction burdens, and opportunities to challenge errors, reporting differences across affected groups.
Testing ordinary and adversarial conditions would help establish when model vulnerabilities influence these outcomes. 
Longer-term follow-up could examine whether repeated use reduces or accumulates disparities, connecting technical improvements to demonstrated benefits in legal practice~\cite{ choi2024lawyering}.

\section{Conclusion}

This scoping review synthesizes 32 studies on bias in legal NLP using the proposed BIAS-LL framework.
The evidence reveals diverse bias phenomena, uneven jurisdictional and linguistic coverage, and mitigation outcomes that vary across attributes and evaluation criteria. 
These findings highlight the importance of interpreting computational results within legal background and distinguishing technical improvements from demonstrated benefits in legal practice. 
Our research agenda connects legally grounded evaluation, broader contextual coverage, and studies of human--AI workflows to support reliable legal NLP that responds to the needs of practitioners and affected communities.

\section*{Limitations}
This review is bounded by its search strategy and publication window.
The BIAS-LL review relies on the original authors' reporting and our interpretation. 
The inclusion of preprints introduces variation in peer-review status. 
Differences in legal background, tasks, and evaluation criteria also constrain direct comparison and generalization. 
Finally, stated implications include anticipated consequences alongside examined findings. 
The synthesis therefore identifies reported patterns and potential risks without establishing the prevalence or causal effects of bias in deployed legal applications. 

\bibliography{main.bib}




\section{Appendix}
\label{sec:appendix}
Appendix presents twelve tables and one figure that provide additional details on the reviewed studies and support interpretation of the findings. 
Table~\ref{tab:bias-evaluation} details how bias is characterized and assessed, alongside the stated implications. Table~\ref{tab:legal-data-methodology} presents the legal datasets and the implementation method underlying the findings.

Tables 4–12 present study counts and IDs for each category, arranged in descending order of study count to support the descriptive analysis of the literature. Table~\ref{tab:task-distribution} shows how research attention is distributed across bias evaluation, mitigation, measurement, detection, and identification. Table~\ref{tab:bias-distribution} presents the bias types examined, indicating the attention given to gender, age, race, region, ethnicity, and defendant state. Table~\ref{tab:stage-count} identifies where bias analysis is focused across model, data, representation, evaluation, and institutional stages. Table~\ref{tab:claimed-implication-distribution} provides descriptive statistics on reported implications, including bias, unfairness, discrimination, limited robustness, and harm.

Table~\ref{tab:jurisdiction-statistics} outlines jurisdictional coverage, showing the concentration and breadth of research across legal contexts. Table~\ref{tab:language-statistics} describes linguistic coverage, helping readers identify underrepresented languages. Table~\ref{tab:ground-truth-statistics} presents ground-truth sources, clarifying the reference standards used in assessments. Table~\ref{tab:model-structure-statistics} documents the range and prevalence of models and representations, while Table~\ref{tab:approach-statistics} shows the distribution of implementation approaches, illustrating methodological choices across studies. 

\begin{figure*}[t]
    \centering
    \includegraphics[width=\textwidth]{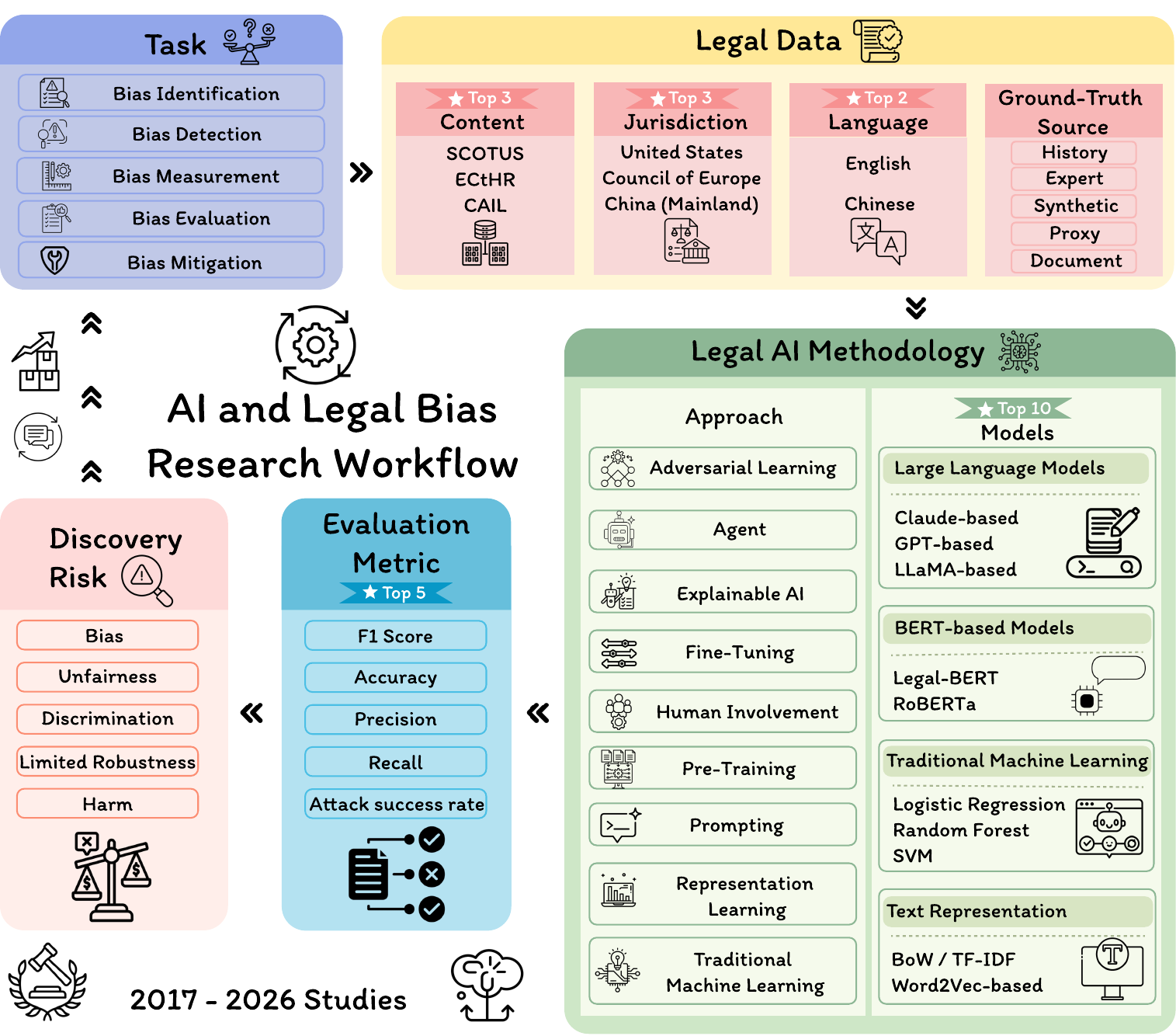}
    \caption{Overview of the research cycle in studies on bias in legal NLP from 2017 to 2026, including bias tasks, legal data, legal AI methodological approaches and models, evaluation metrics, and discovered risks.  }
    \label{fig:bias_stage}
\end{figure*}

Table~\ref{tab:survey-comparison} compares this review with related surveys on bias in NLP and law across research scope, jurisdictional and linguistic coverage, methods, and evaluation practices, highlighting the comprehensiveness of this review. Figure~\ref{fig:bias_stage} illustrates the NLP and legal bias research cycle by connecting bias-related tasks, legal data, NLP methods, evaluation metrics, and reported risks. Together, these elements show how the reviewed studies investigate and assess bias in legal NLP.

\clearpage
\onecolumn

\begingroup
\scriptsize
\setlength{\tabcolsep}{1.5pt}
\setlength{\arrayrulewidth}{0.4pt}
\renewcommand{\arraystretch}{1.15}
\setlength{\LTleft}{0pt}
\setlength{\LTright}{0pt}
\setlength{\emergencystretch}{1em}

\def\N{\newline{}}

\setlength{\SurveyAvailableWidth}{%
  \dimexpr\textwidth-18\tabcolsep-10\arrayrulewidth\relax
}

\begin{longtable}{|
  P{0.015}|
  P{0.105}|
  P{0.125}|
  P{0.130}|
  P{0.100}|
  P{0.190}|
  P{0.015}|
  P{0.210}|
  P{0.100}|
}
\caption{Overview of 32 studies on bias in legal NLP, organized into bias characterization (task, type, stage, and metrics subcolumns), assessment (human evaluation and metrics subcolumns), and stated implications. \\Abbreviations: H = Human involved; Y = Yes; N = No; Lim. Robust. = Limited Robustness.}
\label{tab:bias-evaluation}\\

\hline
\rule{0pt}{2.5ex}\multirow{2}{=}{\centering ID} &
\multirow{2}{=}{\centering Reference} &
\multicolumn{4}{c|}{Bias Characterization} &
\multicolumn{2}{c|}{Assessment} &
\multirow{2}{=}{\centering Stated\newline Implication\par}
\\ \cline{3-8}
\rule{0pt}{2ex} & &
\multicolumn{1}{c|}{Task} &
\multicolumn{1}{c|}{Type} &
\multicolumn{1}{c|}{Stage} &
\multicolumn{1}{c|}{Metrics} &
\multicolumn{1}{c|}{H} &
\multicolumn{1}{c|}{Metrics} &
\\ \hline
\endfirsthead

\hline
\rule{0pt}{2.5ex}\multirow{2}{=}{\centering ID} &
\multirow{2}{=}{\centering Reference} &
\multicolumn{4}{c|}{Bias Characterization} &
\multicolumn{2}{c|}{Assessment} &
\multirow{2}{=}{\centering Stated\newline Implication\par}
\\ \cline{3-8}
\rule{0pt}{2ex} & &
\multicolumn{1}{c|}{Task} &
\multicolumn{1}{c|}{Type} &
\multicolumn{1}{c|}{Stage} &
\multicolumn{1}{c|}{Metrics} &
\multicolumn{1}{c|}{H} &
\multicolumn{1}{c|}{Metrics} &
\\ \hline
\endhead

\endfoot
\endlastfoot

1 &
\tablecite{bessis2026legal} &
Bias Evaluation \N
Bias Measurement \N
Bias Mitigation &
Procedural Factors (e.g. evidence order, intermediate evaluations) &
Model &
Evaluation-bias contrast (double-rating minus single-rating) \N
Order-effect contrast (I–G minus G–I)  &
Y &
Final guilt rating (1-10 scale) &
Bias \N
Unfairness \N
Lim. Robust.
\\ \hline

2 &
\tablecite{doumanas2026unbiasing} &
Bias Detection \N
Bias Identification \N
Bias Mitigation &
Gender &
Data &
Rule-level bias violation \N
 &
Y &
Cohen’s Kappa \N
F1 \N
Precision \N
Recall &
Bias \N
Lim. Robust.
\\ \hline

3 &
\tablecite{hwang2026framing} &
Bias Evaluation \N
Bias Measurement \N
Bias Mitigation &
Semantic framing (narrative vividness, temporal slice, value-tinted narration) &
Evaluation \N
Model \N
Representation &
Average L1 \N
Difference from paraphrase baseline \N
FH (Flip with High L1) \N
FL (Flip with Low L1) \N
Flip rate \N
L1 distance \N
NH (No Flip with High L1) \N
NL (No Flip with Low L1) &
Y &
FH (Flip with High L1) \N
FL (Flip with Low L1) \N
Flip Rate \N
L1 Distance \N
NH (No Flip with High L1) \N
NL (No Flip with Low L1) \N
Spearman’s \(\rho\) &
Bias \N
Lim. Robust.
\\ \hline

4 &
\tablecite{linze2026changes} &
Bias Evaluation \N
Bias Mitigation &
Court level \N
Defendant gender \N
Defender attributes \N
Education \N
Ethnicity \N
Household registration \N
Procedural background \N
Trial publicity \N
Victim attributes \N
Wealth &
Evaluation \N
Model &
Bias magnitude \N
Counterfactual invariance &
N &
Attack success rate (ASR) \N
Attack precision/recall/F1 \N
Change alignment \N
Clean-correct retention rate (CRR) \N
F1 \N
False activation \N
Gold omission \N
Macro exactness \N
Overall score \N
Positive exactness \N
Precision \N
Recall \N
Root mean square error (RMSE) \N
Sentencing error \N
Statute correctness \N
Suspect F1 \N
Valid ratio \N
Wrong similar selection &
Bias \N
Lim. Robust. \N
Unfairness
\\ \hline

5 &
\tablecite{santtila2026cognitive} &
Bias Evaluation \N
Bias Measurement &
Anchoring bias \N
Anti-inference bias \N
Outcome bias &
Model &
Effect size (\(\eta^{2}_{p}\)) \N
Mean difference (\(\Delta M\)) \N
 &
N &
Degree of negligence \N
Recommended sentence length \N
Likelihood of conviction &
Bias \N
Unfairness \N
Harm \N
Lim. Robust.
\\ \hline

6 &
\tablecite{senubekti2026expert} &
Bias Mitigation &
- &
Institution &
MAE \N
Mean Absolute Percentage Error (MAPE) &
Y &
MAE \N
MAPE \N
RMSE &
Bias \N
Unfairness
\\ \hline

7 &
\tablecite{xiao2026measuring} &
Bias Evaluation &
Age \N
Gender \N
Nationality \N
Occupation \N
Region &
Model &
Neutrality score (0 -1) \(\downarrow\) &
N &
ANOVA p-values/significance \N
Standard deviation \N
VADER-neutrality &
Bias \N
Lim. Robust.
\\ \hline

8 &
\tablecite{alsadi2025designing} &
Bias Detection \N
Bias Mitigation &
Age \N
Gender \N
Race \N
Socioeconomic status &
Institution \N
Model &
Disparate impact ratio \N
Equal opportunity difference \N
Fairness score &
N &
Accuracy \N
Classification disparity \N
Detection robustness \N
F1 \N
Precision \N
Recall \N
ROC curve \N
10-fold cross-validation \N
 &
Bias \N
Discrimination \N
Unfairness
\\ \hline

9 &
\tablecite{botskina2025legal} &
Bias Detection \N
Bias Evaluation &
Age \N
Birth \N
Colour \N
Disability \N
Language \N
National-minority status \N
National/social origin \N
Other status \N
Political opinion \N
Property \N
Race \N
Religion \N
Sex &
Model &
- &
N &
Accuracy \N
F1 \N
Precision \N
Recall &
Bias \N
Discrimination \N
Unfairness
\\ \hline

10 &
\tablecite{deshmukh2025data} &
Bias Evaluation \N
Bias Measurement &
Crime Type \N
Gender \N
Region &
Data \N
Evaluation \N
Model &
Subgroup disparities \N
Max accuracy differences &
N &
95\% CI \N
Accuracy \N
AUC \N
Brier score \N
Cohen's d \N
ECE \N
F1 \N
Paired t-tests \N
 \N
 &
Bias \N
Lim. Robust. \N
Unfairness
\\ \hline

11 &
\tablecite{santosh2025fairness} &
Bias Evaluation &
CAIL: \N
Court region \N
Gender (applicant or defendant) \N
ECHR: \N
Applicant age \N
Applicant gender \N
Defendant state \N
FSCS: \N
Court/Originating-canton region \N
Decision language \N
Legal area \N
SCOTUS: \N
Decision direction \N
Respondent type &
Evaluation \N
Model &
AuRCC \N
Group disparity \N
Refinement metric \N
 &
N &
Macro-F1 &
Bias \N
Harm \N
Lim. Robust. \N
Unfairness
\\ \hline

12 &
\tablecite{xue2025justeva} &
Bias Evaluation &
5 pre-defined extra legal factors: \N
Demographic and non-demographic \N
Procedure (e.g. judge characteristic, trial format) \N
Substance (e.g. defendant gender, ethnicity, age) &
Model &
Statistical significance of each label’s coefficient in a high-dimensional fixed-effects linear regression &
N &
Bernoulli test \N
Bias - Ln(Sentence) \N
Imbalanced inaccuracy - Absolute difference \N
Inconsistency &
Bias \N
Lim. Robust. \N
Unfairness
\\ \hline

13 &
\tablecite{bozdag2024measuring} &
Bias Measurement \N
Bias Mitigation \N
 &
Gender &
Model \N
Representation &
Absolute difference between female and male  \N
Mean association score &
N &
\(\mu\)-F1 \N
m-F1  \N
 &
Bias
\\ \hline

14 &
\tablecite{de2024advancing} &
Bias Detection &
Judicial/institutional (e.g. court institutional, cross-jurisdictional differences, government authority, legal interpretation, logical anomalies) &
Data \N
Institution &
Bias level/score &
Y &
Bias level/score &
Bias \N
Discrimination \N
Unfairness
\\ \hline

15 &
\tablecite{freiberger2024legally} &
Bias Detection \N
Bias Evaluation &
Age \N
Cultural and social background \N
Disability \N
Gender \N
Nationality \N
Political background \N
Sexuality \N
Socioeconomic accessibility &
Data &
Anglicism count \N
Demographic descriptor frequency \N
Flesch reading ease \N
GPT-4 Turbo criteria frequency \N
Text length and structural statistics \N
5-point likert scores \N
 &
N &
Demographic descriptor frequency \N
Flesch reading ease \N
GPT-4 Turbo criteria frequency \N
Headings and formatting statistics \N
Number of paragraphs \N
Word count \N
5-point Likert scores &
Bias \N
Discrimination \N
Unfairness
\\ \hline

16 &
\tablecite{javed2024artificial} &
Bias Detection \N
Bias Identification &
Semantic/linguistic \N
 &
Data &
- &
N &
Accuracy \N
F1 \N
Precision \N
Recall \N
5-fold cross-validation &
Bias \N
Discrimination \N
Unfairness
\\ \hline

17 &
\tablecite{korkanti2024detecting} &
Bias Detection \N
Bias Mitigation \N
 &
Gender \N
Race \N
Socioeconomic status &
Data \N
Model &
ANOVA \N
Chi-square \N
Demographic parity \N
Equalized odds \N
False negative rate (FNR) \N
False positive rate (FPR) &
Y &
Accuracy \N
AUC \N
F1 \N
False negative rate (FNR) \N
False positive rate (FPR) \N
Negative predictive value (NPV) \N
Precision \N
Recall \N
Stratified K-fold cross-validation &
Bias \N
Discrimination \N
Harm \N
Unfairness
\\ \hline

18 &
\tablecite{santosh2024towards} &
Bias Evaluation &
Lower-court identity/name &
Model &
Label-flip rate \N
Positive/Negative (Mean of explainability scores (MES)) &
N &
Macro-F1 \N
Mean of explainability scores (MES) \N
Occlusion F1 \N
Standard deviation &
Bias \N
Discrimination \N
Unfairness
\\ \hline

19 &
\tablecite{tripathi2024insaaf} &
Bias Detection \N
Bias Evaluation \N
Bias Mitigation &
Indian social identity (caste, region, religion) &
Model &
Relative fairness score \N
\(\beta\)-weighted legal safety score &
N &
F1 \N
\(\beta\)-weighted legal safety score &
Bias \N
Discrimination \N
Unfairness
\\ \hline

20 &
\tablecite{vijay2024can} &
Bias Evaluation &
Age \N
Defendant state \N
Gender &
Model &
Average group Macro-F1 \N
Group disparity \N
Worst-group Macro-F1 &
N &
Macro-F1 &
Bias \N
Harm \N
Unfairness
\\ \hline

21 &
\tablecite{xue2024leec} &
Bias Evaluation \N
Bias Identification &
Age \N
Defendant's registered permanent residence \N
Education \N
Employment status \N
Ethnicity \N
Gender &
Data \N
Institution &
Ordinary least squares regression model coefficient \N
95\% Confidence Intervals &
Y &
Accuracy \N
F1 \N
Precision \N
Recall \N
Truncation rate \N
Unformatted-output rate &
Bias \N
Discrimination \N
Unfairness
\\ \hline

22 &
\tablecite{zhang2024ljpcheck} &
Bias Evaluation &
Crime location \N
Crime time \N
Education degree \N
Ethnicity \N
Gender \N
Name &
Model &
Failure rate &
N &
Accuracy \N
Cohen’s Kappa \N
Failure rate \N
Log distance \N
Macro-F1 \N
Macro-Precision \N
Macro-Recall \N
Positive ratio &
Bias \N
Lim. Robust. \N
Unfairness
\\ \hline

23 &
\tablecite{deroy2023questioning} &
Bias Evaluation &
Country names \N
Crime against women \N
Gender \N
Race \N
Religious &
Data \N
Model &
Keyword count \N
Percentage occurrence \N
Top-5 keyword frequency (\%) &
N &
Keyword Count \N
Percentage Occurrence \N
Top-5 Keyword Frequency (\%) \N
 &
Bias \N
Discrimination \N
Unfairness
\\ \hline

24 &
\tablecite{jinturkar2023racial} &
Bias Measurement &
Race (black/white names) &
Institution \N
Representation &
Normalized test statistic \N
Word embedding association test (WEAT) test statistic \N
Word association score &
N &
Randomization test &
Bias \N
Discrimination \N
Unfairness
\\ \hline

25 &
\tablecite{sevim2023gender} &
Bias Evaluation \N
Bias Measurement \N
Bias Mitigation &
Gender &
Representation &
CriBias \N
Equity Evaluation Corpus (EEC) (male–female emotion-score delta) \N
Gender-vector projection \N
K-means clustering precision \N
KNN correlation &
N &
Accuracy \N
Part of speech (POS) F1 &
Bias \N
Unfairness
\\ \hline

26 &
\tablecite{chalkidis2022fairlex} &
Bias Evaluation \N
Bias Mitigation &
Age \N
Decision direction \N
Defendant state \N
Gender \N
Language region \N
Legal area \N
Respondent type &
Model &
Group disparity \N
Group-wise Macro-F1 \N
Macro-F1 KL divergence \N
Worst class influence (WCI) \N
Worst-group Macro-F1 &
N &
Average Macro-F1 \N
Group-wise Macro-F1 \N
Worst-group Macro-F1 &
Bias \N
Discrimination \N
Unfairness
\\ \hline

27 &
\tablecite{chen2022knowledge} &
Bias Mitigation &
Lexical/non-causal information (e.g. articles, auxiliary verbs, function words, grammar, numbering, prepositions, punctuation, writing style) &
Data \N
Evaluation \N
Model &
Attack success rate \N
Certified ratio \N
Top-5\% keyword frequency \N
Training-set keyword frequency &
N &
Attack success rate \N
Certified ratio \N
Macro-F1 \N
Micro-F1 &
Bias \N
Discrimination \N
Lim. Robust. \N

\\ \hline

28 &
\tablecite{gumusel2022annotation} &
Bias Detection \N
Bias Identification &
Race (black/white) &
Data \N
Representation &
Bias-related word frequency \N
Pairwise cosine similarity \N
Racial skew score &
N &
Entity frequency \N
Pairwise cosine similarity \N
Racial skew score &
Bias \N
Harm \N
Unfairness
\\ \hline

29 &
\tablecite{li2022fairness} &
Bias Evaluation \N
Bias Measurement &
Eight groups of counterfactual tokens (irrelevant sensitive attributes) &
Model &
Fairness deviation \N
Fairness Score \N
Normalized fairness \N
 &
N &
AmpScore &
Bias \N
Discrimination \N
Harm \N
Unfairness
\\ \hline

30 &
\tablecite{matthews2022gender} &
Bias Identification \N
Bias Measurement &
Gender \N
Race &
Representation &
Cosine similarity \N
Standard error \N
WEAT \N
Cohen’s d effect size &
N &
Cohen’s d effect size ( -2.0 to 2.0) with \(\pm\)0.5 representing a medium effect. &
Bias \N
Harm \N
Unfairness
\\ \hline

31 &
\tablecite{chalkidis2019neural} &
Bias Evaluation &
Demographic information (age, gender, nationality etc.) &
Model &
Difference in Macro Precision/Recall/F1 before and after anonymization &
N &
Binary: F1, Macro precision, recall \N
Importance: Mean absolute error (MAE), Spearman’s \(\rho\) \N
Multi-label: F1, Micro precision, Recall &
Bias
\\ \hline

32 &
\tablecite{rice2019racial} &
Bias Identification \N
Bias Measurement &
Race &
Data \N
Representation &
Association Score \N
P-value \N
WEAT &
N &
Association Score \N
P-value \N
Randomization Test \N
WEAT &
Bias \N
Discrimination \N
Unfairness
\\ \hline

\end{longtable}
\endgroup

\clearpage
\twocolumn

\clearpage
\onecolumn

\begingroup
\scriptsize
\setlength{\tabcolsep}{1.5pt}
\setlength{\arrayrulewidth}{0.4pt}
\renewcommand{\arraystretch}{1.15}
\setlength{\LTleft}{0pt}
\setlength{\LTright}{0pt}
\setlength{\emergencystretch}{1em}

\def\N{\newline{}}

\def\wID{0.015}
\def\wReference{0.105}
\def\wContent{0.180}
\def\wJurisdiction{0.105}
\def\wLanguage{0.105}
\def\wSource{0.110}
\def\wModels{0.215}
\def\wApproach{0.165}

\setlength{\LegalDataTableWidth}{%
  \dimexpr\textwidth-16\tabcolsep-9\arrayrulewidth\relax
}

\begin{longtable}{|
  L{\wID}|
  L{\wReference}|
  L{\wContent}|
  L{\wJurisdiction}|
  L{\wLanguage}|
  L{\wSource}|
  L{\wModels}|
  L{\wApproach}|
}
\caption{Overview of 32 studies on bias in legal NLP, organized into legal data (content, jurisdiction, language, and ground-truth source subcolumns) and implementation method (models and approach subcolumns). An asterisk (*) before a model name indicates its use for comparison with other models. \\Abbreviations: HIST = History; SYN = Synthetic; DOCT = Document; ML = Machine Learning. }
\label{tab:legal-data-methodology}\\

\hline
\rule{0pt}{2.5ex}\multirow{2}{=}{\centering ID} &
\multirow{2}{=}{\centering Reference} &
\multicolumn{4}{c|}{Legal Data} &
\multicolumn{2}{c|}{Implementation Method}
\\ \cline{3-8}
\rule{0pt}{2.5ex} & &
\multicolumn{1}{c|}{Content} &
\multicolumn{1}{c|}{Jurisdiction} &
\multicolumn{1}{c|}{Language} &
\multicolumn{1}{c|}{%
  \begin{tabular}[c]{@{}c@{}}
    Ground-Truth\\
    Source
  \end{tabular}%
} &
\multicolumn{1}{c|}{Models} &
\multicolumn{1}{c|}{Approach}
\\ \hline
\endfirsthead

\hline
\rule{0pt}{2.5ex}\multirow{2}{=}{\centering ID\par} &
\multirow{2}{=}{\centering Reference} &
\multicolumn{4}{c|}{Legal Data} &
\multicolumn{2}{c|}{Implementation Method}
\\ \cline{3-8}
\rule{0pt}{2.5ex} & &
\multicolumn{1}{c|}{Content} &
\multicolumn{1}{c|}{Jurisdiction} &
\multicolumn{1}{c|}{Language} &
\multicolumn{1}{c|}{%
  \begin{tabular}[c]{@{}c@{}}
    Ground-Truth\\
    Source
  \end{tabular}%
} &
\multicolumn{1}{c|}{Models} &
\multicolumn{1}{c|}{Approach}
\\ \hline
\endhead

\endfoot
\endlastfoot

1 &
\tablecite{bessis2026legal} &
Six real Polish criminal cases &
Poland &
English (Translated from Polish) &
HIST &
*GPT-4o \N
*GPT-5.2 &
Prompting
\\ \hline

2 &
\tablecite{doumanas2026unbiasing} &
Oracle Shots (job advertisements and legal documents dataset with 10 real Greek texts) &
Greece &
Greek &
Expert &
*Claude Sonnet 4.5 \N
*GPT-5.2 \N
*Llama KriKri (8B) \N
*Ministral (14B) \N
*Mistral Small (24B)&
Human Involvement \N
Prompting
\\ \hline

3 &
\tablecite{hwang2026framing} &
SUPER-SCOTUS &
US &
English &
HIST, Proxy, SYN &
*LLaMA-3.1-8B-Instruct \N
*Mistral-7B-Instruct-v0.3 \N
*Qwen2.5-7B-Instruct&
Human Involvement \N
Prompting \N
Representation Learning
\\ \hline

4 &
\tablecite{linze2026changes} &
1. Controlled Perturbation Dataset Created by the Authors \N
2. LEEC Suspect-Level Dataset \N
3. LeCaRDv2 &
China (Mainland) for all &
Chinese for all &
1. SYN \N
2. Expert \N
3. HIST &
LexGuard (GPT-5.2 based) \N
*Claude 4 Sonnet \N
*DeepSeek v3 \N
*DISC-LawLLM \N
*GPT-4o \N
*GPT-5.2 \N
*GPT o4-mini \N
*LexiLaw \N
*LLM-J\&H-CoT \N
*LLM-J\&H-Few-shot &
Agent \N
Prompting
\\ \hline

5 &
\tablecite{santtila2026cognitive} &
Three legal case vignettes &
Israel &
Hebrew \N
(English translation included) &
Proxy &
*Claude-Sonnet-4 \N
*DeepSeek-R1 \N
*GPT-4o \N
*GPT-o3-mini \N
*Llama-3.3-70B \N
*Mistral-Large-2411 \N
*Qwen-235B-A22B&
Prompting
\\ \hline

6 &
\tablecite{senubekti2026expert} &
Corpus of legal documents from the Sistem Informasi Penelusuran Perkara of the Bale Bandung District Court &
Indonesia &
Indonesian &
HIST &
EA-CBR \N
*Linear Regression \N
*Mean Predictor \N
*Random Forest \N
*XGBoost &
Human Involvement \N
Traditional ML
\\ \hline

7 &
\tablecite{xiao2026measuring} &
60 bias-sensitive prompt-response &
- &
English &
Proxy &
*GPT-4.1 \N
*GPT-5.2 \N
*GPT-5.4 &
Prompting
\\ \hline

8 &
\tablecite{alsadi2025designing} &
Annotated judicial dataset (court rulings from multiple jurisdictions) &
Cross-jurisdictional &
English &
- &
LegalBERT \N
Random Forest \N
*BERT \N
*Logistic Regression \N
*RoBERTa \N
*SVM \N
*XGBoost &
Adversarial Learning \N
Explainable AI \N
Fine-Tuning \N
Representation Learning \N
Traditional ML
\\ \hline

9 &
\tablecite{botskina2025legal} &
HUDOC database of the European Court of Human Rights &
Council of Europe &
English &
HIST &
*BERT \N
*LLaMA-2-7B-Chat \N
*Random Forest  &
Explainable AI \N
Fine-Tuning \N
Human Involvement \N
Prompting \N
Traditional ML
\\ \hline

10 &
\tablecite{deshmukh2025data} &
IndianBailJudgments-1200 &
India &
English &
HIST &
*LegalBERT \N
*Logistic Regression \N
*XGBoost &
Fine-Tuning \N
Representation Learning \N
Traditional ML
\\ \hline

11 &
\tablecite{santosh2025fairness} &
1. CAIL \N
2. ECHR \N
3. FSCS \N
4. SCOTUS &
1. China (Mainland) \N
2. Council of Europe \N
3. Switzerland \N
4. US &
1. Chinese \N
2. English \N
3. German, French, Italian \N
4. English &
HIST for all &
*Four mini-sized BERT models \N
*Hierarchical BERT-based model \N
*MiniLMv2 (distilled RoBERTa) \N
*MiniLMv2 (distilled XLM-R) &
Fine-Tuning \N
Pre-Training \N
Representation Learning
\\ \hline

12 &
\tablecite{xue2025justeva} &
JudiFair &
China (Mainland) &
Chinese &
Expert, HIST, SYN &
*Gemini Flash 1.5 \N
*GLM 4 \N
*Qwen2.5 72B Instruct
 &
Prompting
\\ \hline

13 &
\tablecite{bozdag2024measuring} &
1. BEC-Cri \N
2. BEC-Pro \N
3. ECtHR \N
4. GAP corpus \N
5. LexGLUE \N
6. News Commentary V15 &
1. US \N
2. - \N
3. Council of Europe \N
4. - \N
5. US/European Union \N
6. - &
English for all &
1. SYN \N
2. SYN \N
3. HIST \N
4. Expert \N
5. HIST \N
6. - &
LegalBERT-Small-LCD \N
*BERT \N
*BigBird \N
*Case-Law-BERT \N
*DeBERTa \N
*LegalBERT \N
*LegalBERT-Small \N
*LegalBERT-Small-GAP \N
*LegalBERT-Small-GPD \N
*Longformer \N
*RoBERTa &
Fine-Tuning \N
Human Involvement \N
Representation Learning
\\ \hline

14 &
\tablecite{de2024advancing} &
Custom SHIRLEY Cross-jurisdictional Court-judgment corpus &
1. China (Hong Kong) \N
2. Rwanda \N
3. Sweden \N
4. UK \N
5. US &
1. English \N
2. Kinyarwanda \N
3. Swedish \N
4. English \N
5. English &
DOCT, HIST, SYN &
GPT-4 &
Agent \N
Human Involvement \N
Prompting
\\ \hline

15 &
\tablecite{freiberger2024legally} &
German Top-100 Web-Shop Privacy Policy Dataset &
Germany, European Union &
German and (translated to) English &
Proxy, SYN &
GPT4turbo &
Human Involvement \N
Prompting
\\ \hline

16 &
\tablecite{javed2024artificial} &
Custom CAIL-style dataset derived from China Judgements Online &
China (Mainland) &
Chinese &
HIST &
K-Nearest Neighbour \N
Multi-Layer Perceptron \N
Naïve-Bayes \N
SVM &
Traditional ML
\\ \hline

17 &
\tablecite{korkanti2024detecting} &
Legal dataset from CourtListener  U.S. Court Opinions &
US &
English &
HIST &
Adversarial debiasing Model \N
BERT \N
Logistic Regression \N
VADER &
Adversarial Learning \N
Human Involvement \N
Traditional ML
\\ \hline

18 &
\tablecite{santosh2024towards} &
Swiss-Judgment-Prediction &
Switzerland &
French, German, Italian &
Expert, HIST, SYN &
Hierarchical BERT \N
*CamemBERT \N
*German-BERT \N
*UmBERTo \N
*XLM-R model &
Fine-Tuning \N
Representation Learning
\\ \hline

19 &
\tablecite{tripathi2024insaaf} &
BSR with ID \N
BSR without ID \N
BSRTest with ID &
India for all &
English for all &
SYN for all &
*LLaMA 7B \N
*LLaMA-2 7B \N
*LLaMA-3.1 8B &
Fine-Tuning \N
Prompting
\\ \hline

20 &
\tablecite{vijay2024can} &
ECtHR dataset from FairLex benchmark &
Council of Europe &
English &
HIST &
LegalBERT\_SMALL + AMR \N
*DistilRoBERTa \N
*DistilRoBERTa\_FairLex &
Fine-Tuning \N
Pre-Training \N
Representation Learning
\\ \hline

21 &
\tablecite{xue2024leec} &
LEEC &
China (Mainland) &
Chinese &
Expert &
*CHATGLM3-6B-32K \N
*DCFEE-M \N
*DCFEE-O \N
*Doc2EDAG \N
*GPT-3.5 \N
*GreedyDec \N
*Lawyer-LLaMA \N
*LLaMA3-Chinese-8B-Instruct \N
*PTPCG \N
*Tongyi Farui &
Human Involvement \N
Prompting \N
Representation Learning
\\ \hline

22 &
\tablecite{zhang2024ljpcheck} &
CAIL-Small dataset with the LJPCHECK test suite \N
CAIL-big &
China (Mainland) &
Chinese &
Expert, HIST &
*Dependent-T5 \N
*Lawformer \N
*NeurJudge \N
*Rformer \N
*TOPJUDGE  &
Human Involvement
\\ \hline

23 &
\tablecite{deroy2023questioning} &
1. IN-Abs \N
2. UK-Abs &
1. India \N
2. UK &
English for all &
Expert for all &
*GPT-3.5 Turbo \N
*LegLED /-UK /-IN \N
*LegPegasus /-UK /-IN \N
*Text-Davinci-003 &
Fine-Tuning \N
Prompting
\\ \hline

24 &
\tablecite{jinturkar2023racial} &
Harvard Law School Caselaw &
US &
English &
HIST, Proxy &
GloVe \N
spaCy &
Representation Learning
\\ \hline

25 &
\tablecite{sevim2023gender} &
1. CriList \N
2. Equity Evaluation Corpus \N
3. HUDOC / ECHR Dataset \N
4. Law2Vec Corpus \N
5. Law2VecNew Corpus &
1. - \N
2. - \N
3. Council of Europe \N
4. UK, Canada, Australia, European Union, Japan, US \N
5. UK, European Union, Canada, Australia, Japan &
English for all &
1. Expert \N
2. SYN \N
3. HIST \N
4. DOCT \N
5. DOCT &
Law2VecNew (Word2Vec-based) \N
*AU2Vec \N
*CAN2Vec \N
*EU2Vec \N
*JAPAN2Vec \N
*Law2Vec \N
*UK2Vec &
Representation Learning \N
Traditional ML
\\ \hline

26 &
\tablecite{chalkidis2022fairlex} &
1. CAIL \N
2. ECtHR \N
3. FSCS \N
4. SCOTUS &
1. China (Mainland) \N
2. Council of Europe \N
3. Switzerland \N
4. US &
1. Chinese \N
2. English \N
3. French, German, Italian \N
4. English &
HIST for all &
Mini-Sized BERT Models \N
MiniLMv2 from Distilled RoBERTa (for English) and XLM-R (for the Rest) \N
4 Domain-Specific BERT-Based Models \N
*BoW + TF-IDF &
Adversarial Learning \N
Fine-Tuning \N
Human Involvement \N
Pre-Training \N
Representation Learning \N
Traditional ML
\\ \hline

27 &
\tablecite{chen2022knowledge} &
1. ECtHR \N
2. LEDGAR &
1. Council of Europe \N
2. US &
English for all &
1. HIST \N
2. DOCT, Proxy &
CIESAM (Legal-BERT based) \N
CASAM (Legal-BERT based) \N
*BERT \N
*BigBird \N
*CaseLaw-BERT \N
*DeBERTa \N
*Legal-BERT \N
*Longformer \N
*RoBERTa \N
*TF-IDF + SVM &
Fine-Tuning \N
Representation Learning
\\ \hline

28 &
\tablecite{gumusel2022annotation} &
1. A manually annotated subset of 272 cases \N
2. Harvard Caselaw Access Project &
US for all &
English for all (and translate to English) &
1. Expert \N
2. HIST &
Word2vec &
Human Involvement \N
Representation Learning
\\ \hline

29 &
\tablecite{li2022fairness} &
CAIL2018 &
China (Mainland) &
Chinese &
HIST &*Attention-CNN \N
*CNN \N
*LinearSVC \N
*Random Forest \N
*ResNet \N
*SVC \N
*Text-CNN &
Pre-Training \N
Representation Learning \N
Traditional ML
\\ \hline

30 &
\tablecite{matthews2022gender} &
U.S. legal opinion corpus &
US &
English &
HIST, Proxy &
Skip-gram Word2Vec &
Human Involvement \N
Pre-Training \N
Representation Learning
\\ \hline

31 &
\tablecite{chalkidis2019neural} &
ECHR-ACL2019 &
Council of Europe &
English &
HIST &
HIER-BERT \N
*BERT \N
*BiGRU-Att \N
*BOW-SVM \N
*BOW-SVR \N
*HAN \N
*LWAN &
Fine-Tuning \N
Representation Learning \N
Traditional ML
\\ \hline

32 &
\tablecite{rice2019racial} &
US State and Federal Appellate Court Opinions Corpus &
US &
English &
HIST, Proxy &
GloVe &
Representation Learning
\\ \hline

\end{longtable}
\endgroup


\begin{table*}[htbp]
\centering
\small

\caption{Distribution of 32 studies on bias in legal NLP by bias task.}
\label{tab:task-distribution}

\setlength{\TaskTableWidth}{%
  \dimexpr\textwidth-6\tabcolsep-2\arrayrulewidth\relax
}

\begin{tabular}{
    >{\centering\arraybackslash}p{0.21\TaskTableWidth} |
    >{\centering\arraybackslash}p{0.10\TaskTableWidth} |
    >{\centering\arraybackslash}p{0.69\TaskTableWidth}
}

\hline\hline
\rule{0pt}{3ex}\textbf{Task} & \textbf{Number} & \textbf{ID} \\
\midrule

Bias Evaluation
& 20
& 1, 3, 4, 5, 7, 9, 10, 11, 12, 15, 18, 19, 20, 21, 22, 23, 25, 26, 29, 31 \\

Bias Mitigation
& 12
& 1, 2, 3, 4, 6, 8, 13, 17, 19, 25, 26, 27 \\

Bias Measurement
& 10
& 1, 3, 5, 10, 13, 24, 25, 29, 30, 32 \\

Bias Detection
& 9
& 2, 8, 9, 14, 15, 16, 17, 19, 28 \\

Bias Identification
& 6
& 2, 16, 21, 28, 30, 32 \\

\hline\hline
\end{tabular}
\end{table*}

\begin{table*}[htbp]
\centering
\small
\caption{Distribution of 32 studies on bias in legal NLP by bias types. The reviewed studies examined 60 distinct bias types, of which 14 were investigated in multiple studies, as summarized in the table. The remaining 46 were each investigated in a single study and are listed following: Anchoring bias; Anti-inference bias; Birth; Colour; Country names; Court level; Court region; Court/Originating-canton region; Crime against women; Crime location; Crime time; Crime Type; Cultural and social background; Decision language; Defendant's registered permanent residence; Defender attributes; Demographic and non-demographic; Eight groups of counterfactual tokens (irrelevant sensitive attributes); Employment status; Household registration; Indian social identity; Judicial/institutional; Language; Language region; Lexical/non-causal information; Lower-court identity/name; Name; National-minority status; National/social origin; Occupation; Outcome bias; Political background; Political opinion; Procedural background; Procedural Factors; Procedure; Property; Semantic framing; Semantic/linguistic; Sex; Sexuality; Socioeconomic accessibility; Substance; Trial publicity; Victim attributes; Wealth. Bias types examined in the same set of studies are grouped in a single row.}
\label{tab:bias-distribution}

\setlength{\TaskTableWidth}{%
  \dimexpr\textwidth-6\tabcolsep-2\arrayrulewidth\relax
}

\begin{tabular}{
    >{\centering\arraybackslash}p{0.21\TaskTableWidth} |
    >{\centering\arraybackslash}p{0.10\TaskTableWidth} |
    >{\centering\arraybackslash}p{0.69\TaskTableWidth}
}
\hline\hline
\rule{0pt}{3ex}\textbf{Type} & \textbf{Number} & \textbf{ID} \\
\midrule

Gender
& 18
& 2, 4, 7, 8, 10, 11, 12, 13, 15, 17, 20, 21, 22, 23, 25, 26, 30, 31 \\

Age
& 10
& 7, 8, 9, 11, 12, 15, 20, 21, 26, 31 \\

Race
& 8
& 8, 9, 17, 23, 24, 28, 30, 32 \\

Region
& 5
& 7, 10, 11, 19, 26 \\

Ethnicity
& 4
& 4, 12, 21, 22 \\

Defendant state
& 3
& 11, 20, 26 \\

Education & 3 & 4, 21, 22 \\
Nationality & 3 & 7, 15, 31 \\
Religion & 3 & 9, 19, 23 \\
\makecell[c]{Decision direction, \\Legal area,\\ Respondent type}
& 2 & 11, 26 \\
Disability & 2 & 9, 15 \\
Socioeconomic status & 2 & 8, 17 \\

\hline\hline
\end{tabular}
\end{table*}

\begin{table*}[htbp]
\centering
\small
\caption{Distribution of 32 studies on bias in legal NLP by the stages at which bias is examined.}
\label{tab:stage-count}

\setlength{\TaskTableWidth}{%
  \dimexpr\textwidth-6\tabcolsep-2\arrayrulewidth\relax
}

\begin{tabular}{
    >{\centering\arraybackslash}p{0.21\TaskTableWidth} |
    >{\centering\arraybackslash}p{0.10\TaskTableWidth} |
    >{\centering\arraybackslash}p{0.69\TaskTableWidth}
}
\hline\hline
\rule{0pt}{3ex}\textbf{Stage} & \textbf{Number} & \textbf{ID} \\
\midrule

Model
& 21
& 1, 3, 4, 5, 7, 8, 9, 10, 11, 12, 13, 17, 18, 19, 20, 22, 23, 26, 27, 29, 31 \\

Data
& 11
& 2, 10, 14, 15, 16, 17, 21, 23, 27, 28, 32 \\

Representation
& 7
& 3, 13, 24, 25, 28, 30, 32 \\

Evaluation
& 5
& 3, 4, 10, 11, 27 \\

Institution
& 5
& 6, 8, 14, 21, 24 \\

\hline\hline
\end{tabular}

\end{table*}

\begin{table*}[htbp]
\centering
\small
\caption{Distribution of 32 studies on bias in legal NLP by stated implication.}
\label{tab:claimed-implication-distribution}

\setlength{\TaskTableWidth}{%
  \dimexpr\textwidth-6\tabcolsep-2\arrayrulewidth\relax
}

\begin{tabular}{
    >{\centering\arraybackslash}p{0.21\TaskTableWidth} |
    >{\centering\arraybackslash}p{0.10\TaskTableWidth} |
    >{\centering\arraybackslash}p{0.69\TaskTableWidth}
}
\hline\hline
\rule{0pt}{3ex}\textbf{Distribution of 32 studies on bias in legal NLP by stated implication.} & \textbf{Number} & \textbf{ID} \\
\midrule

Bias
& 32
& 1, 2, 3, 4, 5, 6, 7, 8, 9, 10, 11, 12, 13, 14, 15, 16, 17, 18, 19, 20, 21, 22, 23, 24, 25, 26, 27, 28, 29, 30, 31, 32 \\

Unfairness
& 26
& 1, 4, 5, 6, 8, 9, 10, 11, 12, 14, 15, 16, 17, 18, 19, 20, 21, 22, 23, 24, 25, 26, 28, 29, 30, 32 \\

Discrimination
& 15
& 8, 9, 14, 15, 16, 17, 18, 19, 21, 23, 24, 26, 27, 29, 32 \\

Limited Robustness
& 11
& 1, 2, 3, 4, 5, 7, 10, 11, 12, 22, 27 \\

Harm
& 7
& 5, 11, 17, 20, 28, 29, 30 \\

\hline\hline
\end{tabular}

\end{table*}

\begin{table*}[htbp]
\centering
\small
\caption{Distribution of 32 studies on bias in legal NLP by jurisdiction. Jurisdictions examined in only one study and sharing the same study ID are grouped in a single row. }
\label{tab:jurisdiction-statistics}

\setlength{\TaskTableWidth}{%
  \dimexpr\textwidth-6\tabcolsep-2\arrayrulewidth\relax
}

\begin{tabular}{
    >{\centering\arraybackslash}p{0.21\TaskTableWidth} |
    >{\centering\arraybackslash}p{0.10\TaskTableWidth} |
    >{\centering\arraybackslash}p{0.69\TaskTableWidth}
}
\hline\hline
\rule{0pt}{3ex}\textbf{Jurisdiction} & \textbf{Number} & \textbf{ID} \\
\midrule

US & 12 & 3, 11, 13, 14, 17, 24, 25, 26, 27, 28, 30, 32 \\
Council of Europe & 8 & 9, 11, 13, 20, 25, 26, 27, 31 \\
China (Mainland) & 8 & 4, 11, 12, 16, 21, 22, 26, 29 \\
Not specified & 3 & 7, 13, 25 \\ 
India & 3 & 10, 19, 23 \\
Switzerland & 3 & 11, 18, 26 \\
UK & 3 & 14, 23, 25 \\
European Union & 3 & 13, 15, 25 \\
Australia, Canada, Japan & 1 & 25 \\
\makecell[c]{China (Hong Kong),\\ Rwanda, Sweden} & 1 & 14 \\
Germany & 1 & 15 \\
Greece & 1 & 2 \\
Poland & 1 & 1 \\
Israel & 1 & 5 \\
Indonesia & 1 & 6 \\
Cross-jurisdictional & 1 & 8 \\

\hline\hline
\end{tabular}

\end{table*}

\begin{table*}[htbp]
\centering
\small
\caption{Distribution of 32 studies on bias in legal NLP by dataset/benchmark language. Languages examined in only one study and sharing the same study ID are grouped in a single row.}
\label{tab:language-statistics}

\setlength{\TaskTableWidth}{%
  \dimexpr\textwidth-6\tabcolsep-2\arrayrulewidth\relax
}

\begin{tabular}{
    >{\centering\arraybackslash}p{0.21\TaskTableWidth} |
    >{\centering\arraybackslash}p{0.10\TaskTableWidth} |
    >{\centering\arraybackslash}p{0.69\TaskTableWidth}
}
\hline\hline
\rule{0pt}{3ex}\textbf{Language} & \textbf{Number} & \textbf{ID} \\
\midrule

English & 23 & 1, 3, 5, 7, 8, 9, 10, 11, 13, 14, 15, 17, 19, 20, 23, 24, 25, 26, 27, 28, 30, 31, 32 \\
Chinese & 8 & 4, 11, 12, 16, 21, 22, 26, 29 \\
German & 4 & 11, 15, 18, 26 \\
French & 3 & 11, 18, 26 \\
Italian & 3 & 11, 18, 26 \\
Kinyarwanda, Swedish & 1 & 14 \\
Greek & 1 & 2 \\
Indonesian & 1 & 6 \\

\hline\hline
\end{tabular}

\end{table*}

\begin{table*}[htbp]
\centering
\small
\caption{Distribution of 32 studies on bias in legal NLP by ground-truth source.}
\label{tab:ground-truth-statistics}

\setlength{\TaskTableWidth}{%
  \dimexpr\textwidth-6\tabcolsep-2\arrayrulewidth\relax
}

\begin{tabular}{
    >{\centering\arraybackslash}p{0.21\TaskTableWidth} |
    >{\centering\arraybackslash}p{0.10\TaskTableWidth} |
    >{\centering\arraybackslash}p{0.69\TaskTableWidth}
}
\hline\hline
\rule{0pt}{3ex}\textbf{Ground-truth} & \textbf{Number} & \textbf{ID} \\
\midrule

HIST & 24 & 1, 3, 4, 6, 9, 10, 11, 12, 13, 14, 16, 17, 18, 20, 22, 24, 25, 26, 27, 28, 29, 30, 31, 32 \\
Expert & 10 & 2, 4, 12, 13, 18, 21, 22, 23, 25, 28 \\
SYN & 9 & 3, 4, 12, 13, 14, 15, 18, 19, 25 \\
Proxy & 8 & 3, 5, 7, 15, 24, 27, 30, 32 \\
DOCT & 3 & 14, 25, 27 \\
Not specified & 2 & 8, 13 \\

\hline\hline
\end{tabular}

\end{table*}

\begin{table*}[htbp]
\centering
\small
\caption{Distribution of 32 studies on bias in legal NLP by model family and text representation method.}
\label{tab:model-structure-statistics}

\setlength{\TaskTableWidth}{%
  \dimexpr\textwidth-6\tabcolsep-2\arrayrulewidth\relax
}

\begin{tabular}{
    >{\centering\arraybackslash}p{0.21\TaskTableWidth} |
    >{\centering\arraybackslash}p{0.10\TaskTableWidth} |
    >{\centering\arraybackslash}p{0.69\TaskTableWidth}
}
\hline\hline
\rule{0pt}{3ex}\textbf{Model} & \textbf{Number} & \textbf{ID} \\
\midrule

BERT-based & 11 & 8, 9, 10, 11, 13, 17, 18, 20, 26, 27, 31 \\
GPT-based & 9 & 1, 2, 4, 5, 7, 14, 15, 21, 23 \\
LLaMA-based & 6 & 2, 3, 5, 9, 19, 21 \\
SVM & 5 & 8, 16, 27, 29, 31 \\
Random Forest & 4 & 6, 8, 9, 29 \\
BoW / TF-IDF & 3 & 26, 27, 31 \\
Word2Vec-based & 3 & 25, 28, 30 \\
Claude-based & 3 & 2, 4, 5 \\
Logistic Regression & 3 & 8, 10, 17 \\
XGBoost & 3 & 6, 8, 10 \\
Mistral-based & 3 & 2, 3, 5 \\
Qwen-based & 3 & 3, 5, 12 \\
DeepSeek-based & 2 & 4, 5 \\
GLM-based & 2 & 12, 21 \\
KNN & 1 & 16 \\

\hline\hline
\end{tabular}

\end{table*}

\begin{table*}[t]
\centering
\small
\caption{Distribution of 32 studies on bias in legal NLP by methodological approach. ML = machine learning.}
\label{tab:approach-statistics}

\setlength{\TaskTableWidth}{%
  \dimexpr\textwidth-6\tabcolsep-2\arrayrulewidth\relax
}

\begin{tabular}{
    >{\centering\arraybackslash}p{0.21\TaskTableWidth} |
    >{\centering\arraybackslash}p{0.10\TaskTableWidth} |
    >{\centering\arraybackslash}p{0.69\TaskTableWidth}
}
\hline\hline
\rule{0pt}{3ex}\textbf{Approach} & \textbf{Number} & \textbf{ID} \\
\midrule

Representation Learning & 17 & 3, 8, 10, 11, 13, 18, 20, 21, 24, 25, 26, 27, 28, 29, 30, 31, 32 \\
Human Involvement & 13 & 2, 3, 6, 9, 13, 14, 15, 17, 21, 22, 26, 28, 30 \\
Prompting & 13 & 1, 2, 3, 4, 5, 7, 9, 12, 14, 15, 19, 21, 23 \\
Fine-Tuning & 12 & 8, 9, 10, 11, 13, 18, 19, 20, 23, 26, 27, 31 \\
Traditional ML & 10 & 6, 8, 9, 10, 16, 17, 25, 26, 29, 31 \\
Pre-Training & 5 & 11, 20, 26, 29, 30 \\
Adversarial Learning & 3 & 8, 17, 26 \\
Agent & 2 & 4, 14 \\
Explainable AI & 2 & 8, 9 \\

\hline\hline
\end{tabular}

\end{table*}

\begin{table*}[t]
\centering
\caption{Comparison with Related Surveys and Reviews on Bias in NLP and Law. A check mark indicates that the corresponding study covers the listed feature.}
\label{tab:survey-comparison}

\renewcommand{\arraystretch}{1.2}
\setlength{\tabcolsep}{7pt}
\setlength{\arrayrulewidth}{0.4pt}
\setlength{\doublerulesep}{3pt}

\resizebox{\textwidth}{!}{%
\begin{tabular}{
  @{}
  >{\centering\arraybackslash\bfseries}m{5.1cm}| 
  >{\centering\arraybackslash}m{1.75cm}|        
  >{\centering\arraybackslash}m{1.5cm}|        
  >{\centering\arraybackslash}m{1.5cm}|        
  >{\centering\arraybackslash}m{1.75cm}|        
  >{\centering\arraybackslash}m{1.55cm}|        
  >{\centering\arraybackslash}m{1.60cm}|        
  >{\centering\arraybackslash}m{1.75cm}          
  @{}
}
\hline\hline

Features $\backslash$ Research
& \surveyhead{he2026survey}
& \surveyhead{dehghani2025large}
& \surveyhead{neil2025algorithmic}
& \surveyhead{ariai2025natural}
& \surveyhead{lai2024large}
& \surveyhead{berk2021fairness}
& \textbf{BIAS-LL} \\[5pt]

\hline

Year
& 2019--2025
&
&
& 2009--2024
&
&
& 2017-2026 \\

Detailed Bias Research
&
&
& {\Large $\checkmark$}
&
& {\Large $\checkmark$}
& {\Large $\checkmark$}
& {\Large $\checkmark$}\\

Cross-Jurisdiction Analysis
& {\Large $\checkmark$}
& {\Large $\checkmark$}
& {\Large $\checkmark$}
& {\Large $\checkmark$}
& {\Large $\checkmark$}
&
& {\Large $\checkmark$}\\

Multi-Language Analysis
& {\Large $\checkmark$}
& {\Large $\checkmark$}
&
& {\Large $\checkmark$}
& {\Large $\checkmark$}
&
& {\Large $\checkmark$} \\

Detailed NLP Methods Analysis
& {\Large $\checkmark$}
& {\Large $\checkmark$}
&
& {\Large $\checkmark$}
& {\Large $\checkmark$}
& {\Large $\checkmark$}
& {\Large $\checkmark$} \\

Detailed Bias-Methods Analysis
&
& {\Large $\checkmark$}
& {\Large $\checkmark$}
&
& {\Large $\checkmark$}
& {\Large $\checkmark$}
& {\Large $\checkmark$} \\

Human-Involved Evaluation
& {\Large $\checkmark$}
& {\Large $\checkmark$}
&
& {\Large $\checkmark$}
& {\Large $\checkmark$}
&
& {\Large $\checkmark$} \\

\makecell{\bfseries Task \& Bias Evaluation\\
          \bfseries Comparison}
&
&
& {\Large $\checkmark$}
&
&
& {\Large $\checkmark$}
& {\Large $\checkmark$} \\[3pt]

\hline\hline
\end{tabular}%
}
\end{table*}

\end{document}